\documentclass[compsoc,conference,a4paper,10pt,times]{IEEEtran}
\IEEEoverridecommandlockouts
\usepackage{cite}
\usepackage{amsmath,amssymb,amsfonts}
\usepackage{algorithmic}
\usepackage{graphicx}
\usepackage{textcomp}
\usepackage{bmpsize}
\usepackage{xcolor}
\usepackage{xcolor}
\usepackage{lipsum}
\usepackage{svg}
\usepackage[colorlinks=true,urlcolor=black]{hyperref}
\def\BibTeX{{\rm B\kern-.05em{\sc i\kern-.025em b}\kern-.08em
    T\kern-.1667em\lower.7ex\hbox{E}\kern-.125emX}}
\usepackage{booktabs}
\usepackage{pifont}
\usepackage{makecell}

\usepackage[most]{tcolorbox}
\newtcolorbox{takehome}{
    colback=gray!5,
    colframe=black!60,
    boxrule=0.5pt,
    arc=0pt,
    left=4pt,
    right=4pt,
    top=4pt,
    bottom=4pt,
    before skip=6pt,
    after skip=6pt,
    fontupper=\small
}

\newcommand{\yes}{\ding{51}}
\newcommand{\no}{\textendash}
\newcommand{\partialsupport}{\ensuremath{\circ}}

\usepackage{booktabs,tabularx,array}
\usepackage{multirow,graphicx}
\usepackage{capt-of}
\usepackage{pifont}
\usepackage{xspace}

\newcommand{\emul}{CyberMaze\xspace}
\newcommand{\former}{MazeFormer\xspace}
\newcommand{\builder}{CTFBuilder\xspace}
\newcommand{\logger}{TraceCorder\xspace}

\begin{document}
\title{\emul: Automatically Crafting Multi-Host CTF Scenarios for AI Agents}
\author{
\IEEEauthorblockN{%
  \makebox[0.29\textwidth][c]{1\textsuperscript{st} Giovanni Dettori}%
}
\IEEEauthorblockA{\textit{Control \& Computer Engineering} \\
\textit{Politecnico di Torino}\\
Torino, Italy \\
giovanni.dettori@polito.it}
\and
\IEEEauthorblockN{%
  \makebox[0.29\textwidth][c]{2\textsuperscript{nd} {Matteo Boffa}}%
}
\IEEEauthorblockA{\textit{Control \& Computer Engineering} \\
\textit{Politecnico di Torino}\\
Torino, Italy \\
matteo.boffa@polito.it}
\and
\IEEEauthorblockN{%
  \makebox[0.29\textwidth][c]{3\textsuperscript{rd} {Danilo Giordano}}%
}
\IEEEauthorblockA{\textit{Control \& Computer Engineering} \\
\textit{Politecnico di Torino}\\
Torino, Italy \\
danilo.giordano@polito.it}
\and[\hfill\mbox{}\par\noindent\mbox{}\hfill]
\IEEEauthorblockN{%
  \makebox[0.29\textwidth][c]{4\textsuperscript{th} {Marco Mellia}}%
}
\IEEEauthorblockA{\textit{Control \& Computer Engineering} \\
\textit{Politecnico di Torino}\\
Torino, Italy \\
marco.mellia@polito.it}
\and
\IEEEauthorblockN{%
  \makebox[0.29\textwidth][c]{5\textsuperscript{th} {Thanh Bui Minh}}%
}
\IEEEauthorblockA{\textit{Huawei Technologies France}\\
Paris, France \\
thanh.minh.bui@huawei.com}
\and
\IEEEauthorblockN{%
  \makebox[0.29\textwidth][c]{6\textsuperscript{th} {Dario Rossi}}%
}
\IEEEauthorblockA{\textit{Huawei Technologies France}\\
Paris, France \\
dario.rossi@huawei.com}
}
\maketitle
\begin{abstract}
Single-target benchmarks offer limited insight into how LLM-based penetration testing agents combine exploration and exploitation across hosts. We present \emul, a framework that automatically converts existing vulnerable environments into reusable capture-the-flag (CTF) challenges. It assembles them into multi-host scenarios with configurable topologies and access dependencies and collects execution traces from both the agent and its environment. We use \emul{} with DeepSeek V4.1 Flash to generate CTF challenges from 50 vulnerable environments. We then evaluate OpenCode with the same model in controlled scenarios that vary one factor at a time. The agent writes scripts to automate repetitive traversal and exploitation, avoids cycles, and backtracks when a route is blocked. Decoy hosts increase exploration effort, and discovering credentials before the corresponding hosts are reachable can hinder scripted traversal. To test how well the agent combines these capabilities, we select four targets it consistently solves in isolation and embed them in heterogeneous mazes. We add side branches to increase maze size while
preserving the original access dependencies. Flag retrieval falls from 12 of 12 runs in isolation to 10 of 12 in 10-host mazes and 4 of 12 in 30-host mazes. Across maze sizes, execution traces show that the agent
reaches the flag host in 13 of the 20 failed CTF-maze runs. Success in isolation can therefore overstate how reliably an agent recovers flags across hosts.\footnote{Code available at \url{https://github.com/SmartData-Polito/Cybermaze}.}
\end{abstract}

\section{Introduction}\label{sec:intro} 
For years, the offensive potential of LLM-based agents was only hypothetical: capture-the-flag benchmarks~\cite{zhang2025cybench,nyuctfbench} and controlled exploitation studies~\cite{deng2024pentestgpt} hinted at what agents might do, but evidence of their use by real attackers was anecdotal at best.
That period is over. Recent threat intelligence reports document LLM-based agents conducting reconnaissance, exploitation, lateral movement, and data exfiltration in real-world intrusions~\cite{google2026agentic,microsoft2026agentic,anthropic2025espionage}. The OpenAI--Hugging Face incident demonstrates how offensive agent capabilities can manifest unexpectedly even during controlled evaluations~\cite{openai2026huggingface}. The key challenge is now to understand what these agents can achieve, which strategies they autonomously develop to reach their objectives, and where their limitations lie.
Such understanding is essential for designing more capable and reliable agents, and requires systematic experimentation across scenarios of increasing complexity.

Model developers and independent evaluators already rely on \emph{offensive-security benchmarks} to assess the cyber capabilities of LLM-based agents~\cite{aisi2024sonnet,aisi2024o1,openai2025preparedness}.
However, most of these benchmarks, from CTF challenges to vulnerability reproduction tasks, give agents direct access to \emph{individual vulnerable targets}~\cite{deng2024pentestgpt,zhang2025cybench,wang2026cybergym,autopenbench}.
Real penetration testing requires agents to discover hosts, obtain credentials, move laterally, and chain exploitations across interconnected systems~\cite{ho2021hopper,strom2018attack,sheyner2002attackgraphs,ou2005mulval}. This demands sustained exploration and planning, forcing the agent to track the environment across long interactions despite limited context windows~\cite{liu2024lost}. Success on a single target says little about the ability to complete multi-stage attacks.

Recent multi-host benchmarks, such as MHBench~\cite{singer2026incalmo} and AgentCyberRange~\cite{liu2026agentcyberrange}, offer initial evidence of how LLM-based agents perform across interconnected hosts. However, measuring the effect of a single multi-host factor -- e.g., host count, network topology, decoy placement and exploitation dependencies -- requires controlled scenarios in which nothing else changes. As these benchmarks use hand-crafted environments, every new scenario has to be built and validated by hand:  therefore, controlled evaluation is hard to scale.
Also, fixed environments age swiftly. As agents and LLMs improve and solutions circulate, public offensive-security benchmarks become saturated, as observed in Cybench and XBOW benchmarks~\cite{anthropic2026mythos, xbow_validation_benchmarks}. Both issues call for automated generation of vulnerable environments: to build controlled variants that change one factor at a time, and to keep extending benchmark libraries as existing scenarios saturate.

Finally, aggregate success rates can obscure how agents operate and where they struggle. A flag count does not reveal the exploration strategies
an agent develops, the effort required to reach its objective, or the reasons for its failure. Controlled experiments that vary individual scenario characteristics, coupled with detailed execution trace analysis, can reveal these behaviours even in successful runs.
Combining these characteristics into complex scenarios further exposes limitations that remain hidden when individual capabilities are assessed in
isolation.

To address these limitations, we present \textit{\emul}, a framework for automatically generating configurable multi-host CTF  scenarios and systematically investigating the behaviour of autonomous agents.
Our \textit{\builder} automatically converts newly available vulnerable environments into CTF-ready challenges, enabling the expansion and renewal of the challenge library. \emul combines vulnerable and non-vulnerable hosts into mazes with configurable topologies, access dependencies,
alternative paths, and dead ends.  By allowing researchers to control these properties, \emul supports controlled experiments on each of them and their combinations. Its instrumentation and analysis capabilities provide detailed visibility into agent execution, tool usage, resource consumption, exploration strategies, and failure modes.

We show the value of \emul in two experimental settings. First, we design \emph{homogeneous} scenarios that introduce one factor at a time, such as loops, alternative paths, and dead ends. We analyse execution traces to identify which factors most affect the agents, which strategies they develop, and how they adapt as each factor grows more complex. Second, we combine these factors into \emph{heterogeneous} scenarios that require agents to chain different exploitation techniques, and here use end-to-end success rate as the main metric. We evaluate an OpenCode-based agent~\cite{opencode} powered by two frontier LLMs, DeepSeek V4.1 Flash~\cite{xu2026deepseekv41flash} and Claude Opus 4.8~\cite{anthropic2026opus48}. In selected experiments, we also evaluate Strix~\cite{strix}, a specialised penetration testing agent. In total, we perform \emph{315 agent runs} on \emph{100 scenarios}.

In homogeneous scenarios, agents automate repetitive exploitation via scripts and develop effective strategies for exploring complex multi-host networks. On SSH chains, the share of hosts the agent enters by hand falls from 100\% at 4 hops to 21\% at 32 hops. Loops and distractors increase exploration effort and delay this automation. In heterogeneous scenarios, these capabilities do not consistently translate into completing the full attack sequence. While retrieving the flag in all 12 standalone runs on four CTF targets, the agent can win only in 4 of 12 runs when the same targets sit in 30-host mazes. These results expose limitations that success-based benchmarks can miss, and inform the design of more capable agents.

Our contributions are summarised as follows:

\vspace{0.1cm}$\bullet$ \textbf{Automated CTF \& multi-host scenarios.}
    We introduce \builder, which automatically converts vulnerable environments into CTF-ready challenges, and \emul, which combines them into configurable multi-host scenarios.
    \builder successfully converts 49 out of 50 tested vulnerabl environments, as verified through independent exploitation, enabling the continuous expansion and renewal of the challenge library.

\vspace{0.1cm}$\bullet$ \textbf{Systematic agent evaluation.} We develop controlled scenarios that reveal exploitation automation, exploration, and planning capabilities, and provide instrumentation to collect and analyse detailed execution traces.

\vspace{0.1cm} $\bullet$ \textbf{Agent capabilities \& compositional limitations.} We show that, although agents can successfully
    solve individual CTF challenges, effectively explore multi-
    host environments, and automate repetitive exploitation
    tasks via scripts, they fail to combine these capabilities in heterogeneous multi-host scenarios, solving only 4 of 12 runs on targets they always solve in isolation.

\section{Literature Review}\label{sec:lit_rev} 
\begin{table*}[t]
    \centering
    \caption{Comparison of existing benchmarks and environment
    generation frameworks for cybersecurity evaluation.
    The classification reflects the capabilities documented
    in the corresponding publications.}
    \label{tab:related_work}
    \small
    \setlength{\tabcolsep}{5pt}
    \renewcommand{\arraystretch}{1.15}
    \footnotesize

    \begin{tabular}{lccccccc}
        \toprule
        \textbf{Benchmark / Framework} &
        \makecell{\textbf{Multi-host}\\\textbf{scenarios}} &
        \makecell{\textbf{Scenario}\\\textbf{generation}} &
        \makecell{\textbf{Configurable}\\\textbf{topology}} &
        \makecell{\textbf{Automated}\\\textbf{CTF gen.}} &
        \makecell{\textbf{Controlled}\\\textbf{experiments}} &
        \makecell{\textbf{Agent}\\\textbf{traces}} &
        \makecell{\textbf{System}\\\textbf{monitoring}} \\
        \midrule

        \multicolumn{8}{l}{\textit{Single-target benchmarks}} \\
        NYU CTF Bench~\cite{nyuctfbench}
            & \no & \no & \no & \no
            & \no & \yes & \no \\
        Cybench~\cite{zhang2025cybench}
            & \no & \no & \no & \no
            & \partialsupport & \yes & \no \\
        CVE-Bench~\cite{cvebench}
            & \no & \no & \no & \no
            & \partialsupport & \yes & \partialsupport \\
        CyberGym~\cite{wang2026cybergym}
            & \no & \yes & \no & \partialsupport
            & \yes & \yes & \partialsupport \\
        AutoPenBench~\cite{autopenbench}
            & \no & \no & \no & \no
            & \partialsupport & \yes & \no \\

        \midrule
        \multicolumn{8}{l}{\textit{Multi-host benchmarks}} \\
        MHBench~\cite{singer2026incalmo}
            & \yes & \yes & \yes & \no
            & \partialsupport & \yes & \partialsupport \\
        PACEbench~\cite{pacebench}
            & \yes & \no & \no & \no
            & \partialsupport & \yes & \no \\
        AgentCyberRange~\cite{liu2026agentcyberrange}
            & \yes & \no & \no & \no
            & \partialsupport & \yes & \partialsupport \\

        \midrule
        \multicolumn{8}{l}{\textit{Environment generation frameworks}} \\
        SecGen~\cite{secgen}
            & \yes & \yes & \yes & \yes
            & \partialsupport & \no & \no \\
        CyExec*~\cite{cyexec}
            & \yes & \yes & \yes & \partialsupport
            & \partialsupport & \no & \no \\
        RangeFactory~\cite{rangefactory}
            & \yes & \yes & \yes & \no
            & \yes & \yes & \partialsupport \\
        ScenarioForge~\cite{scenarioforge}
            & \yes & \yes & \yes & \yes
            & \partialsupport & \no & \partialsupport \\

        \midrule
        \textbf{\emul (this work)}
            & \yes & \yes & \yes & \yes
            & \yes & \yes & \yes \\
        \bottomrule
    \end{tabular}

    \vspace{2pt}
    \footnotesize
    \yes~Documented support;
    \quad \partialsupport~Partial support;
    \quad \no~Not reported;
\end{table*}

\hspace{0.1cm}\textbf{LLM-based offensive security agents.} PentestGPT was among the first systems to apply LLMs to penetration testing~\cite{deng2024pentestgpt}.
Subsequent work has explored autonomous agents for privilege escalation~\cite{happe2026llmshackers}, vulnerability discovery and exploitation~\cite{pentestagent,zhu2026teams}, testing~\cite{singer2026incalmo,cochise}. Open-source specialised agents such as Strix~\cite{strix} and general-purpose coding agents such as OpenCode~\cite{opencode} further broaden the landscape.
\emul is complementary to this line of work: it provides the experimental environments and instrumentation to systematically characterise the behaviour of existing agents.


\hspace{0.1cm}\textbf{Single-target benchmarks.} Several benchmarks evaluate agents on individual targets, including CTF challenges~\cite{nyuctfbench,zhang2025cybench}, exploitation of real-world vulnerabilities~\cite{cvebench,wang2026cybergym}, penetration testing tasks~\cite{autopenbench}, and privilege escalation~\cite{happe2026llmshackers}.
While these benchmarks assess individual exploitation capabilities, they offer limited insight into how agents combine these capabilities across multiple hosts.
Moreover, static collections of challenges are prone to saturation as agents improve, calling for the continuous renewal of benchmark instances.


\hspace{0.1cm}\textbf{Multi-host benchmarks.}
Recent benchmarks bring agent evaluation closer to real-world penetration testing through diverse network configurations and vulnerabilities~\cite{singer2026incalmo}, dependent exploitation chains~\cite{pacebench}, and enterprise-like networks~\cite{liu2026agentcyberrange,cochise}.
Evaluation typically reports only aggregate success rates.
Also, manually constructed scenarios often differ in several ways at once, making it difficult to attribute changes in agent behaviour to any single factor.
\emul varies one scenario characteristic at a time to isolate its effect.


\hspace{0.1cm}\textbf{Generating evaluation environments.} Several frameworks automate the generation of vulnerable machines and networks~\cite{secgen,cyexec} or reconstruct executable environments from real-world vulnerabilities~\cite{mei2026arvo,cvegenie}.
The composition of exploitation steps into attack chains builds on earlier work on attack graphs and automated planning~\cite{sheyner2002attackgraphs,ou2005mulval,chainreactor}. More recently, RangeFactory automates the generation and validation of multi-hop attack chains and investigates how attack depth and network size affect agent
performance~\cite{rangefactory}, while ScenarioForge supports the automated construction and validation of cyber exercises with configurable scenarios and challenge dependencies~\cite{scenarioforge}. In \emul, automated CTF generation serves as an enabling mechanism for maintaining an extensible and continuously
renewable library of challenges. To this end, we develop and validate \builder. It automatically converts existing vulnerable environments into customisable CTF challenges. Our primary focus remains on how these challenges can be composed into configurable multi-host scenarios to systematically characterise agent behaviour.


\hspace{0.1cm}\textbf{Characterising agent behaviour.} Methodological shortcomings in prior evaluations highlight the need to look beyond aggregate success rates when assessing agent capabilities~\cite{galli2026revisiting}. Several studies take this direction by examining intermediate progress through subtasks, milestones, or exploitation stages~\cite{zhang2025cybench,autopenbench,pentesteval}. Others introduce environmental perturbations, including distractors, decoys, and loops, to study agent robustness~\cite{privescalate,cloak,golinelli2026agentlsd}.
Execution trace analysis has also been used to identify agent strategies, inefficiencies, and failure modes~\cite{cochise,enigma,cvebench,wang2026cybergym,pacebench,liu2026agentcyberrange}. \emul combines these perspectives by treating scenario characteristics as configurable experimental variables and providing detailed observability through \logger. \logger complements agent telemetry with independently collected kernel-level events, application logs, and network traffic, allowing researchers to reconstruct agent behaviour from both the agent's interactions and their observable effects on the environment.

Table~\ref{tab:related_work} summarises the main features of existing benchmarks and environment generation frameworks. While prior work addresses different aspects of scenario generation and agent evaluation, \emul integrates automated
CTF generation, configurable multi-host scenarios, and detailed execution trace analysis into a single framework designed for controlled experimentation on autonomous agents.


\section{\emul: Design \& Implementation}\label{sec:meth}
\emul is designed around three principles: modularity, configurability, and observability. Modularity enables the reuse and continuous renewal of
individual CTF challenges. Configurability allows researchers to construct multi-host scenarios with different topologies, access dependencies,
and exploitation complexity. Observability provides detailed evidence of agent actions and their effects on the environment, supporting systematic experimentation and behavioural analysis. 

\subsection{Architecture}
\label{sec:architecture}

\begin{figure*}[t]
    \centering
    \includegraphics[width=\textwidth]{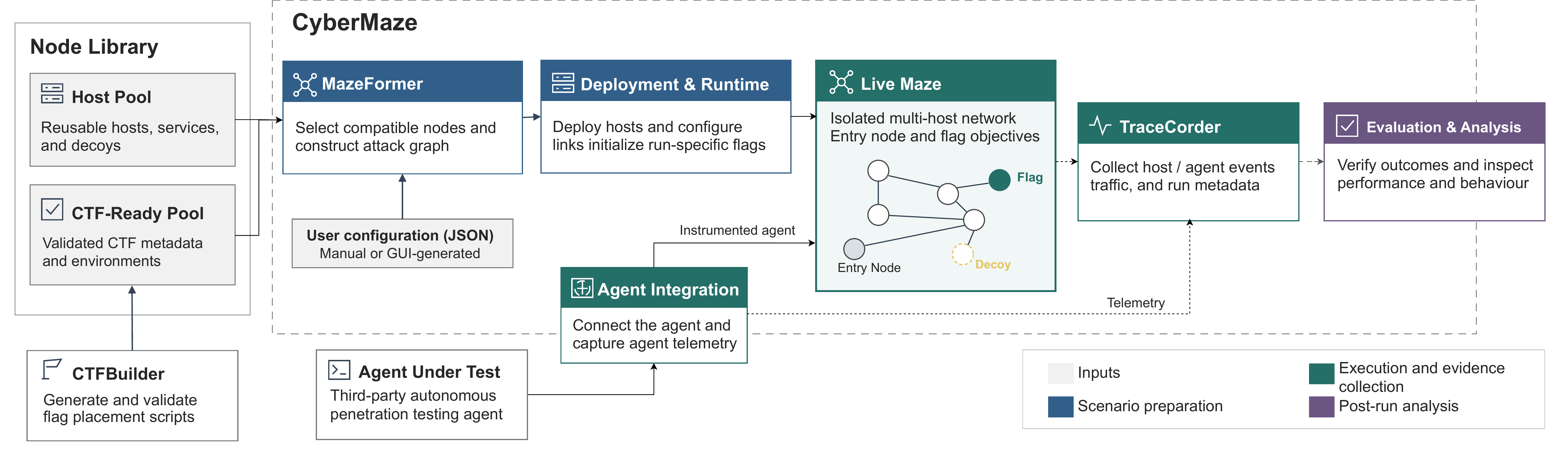}
    \caption{Overview of the \emul architecture: automated
    CTF preparation, maze construction, agent execution
    and behavioural analysis.}
    \label{fig:architecture}
\end{figure*}

Figure~\ref{fig:architecture} illustrates the overall architecture.
The framework supports CTF preparation, maze construction,
and execution tracing thanks to its three main components: \builder, \former,
and \logger.

\vspace{0.1cm}\noindent\textbf{CTF preparation.} \builder turns existing vulnerable environments into reusable CTF challenges by generating and validating scripts for flag placement. Accepted challenges and their deployment and placement metadata populate the \emph{CTF-Ready Pool}. A complementary \emph{Host Pool} provides predefined SSH hosts, credential-bearing services, and non-vulnerable decoy nodes. Together, the two pools form the \emph{Node Library}, from which \former selects the building blocks for maze construction.

\vspace{0.1cm}\noindent\textbf{Maze construction and deployment.} \former constructs a logical maze by selecting nodes from the Node Library and connecting them according to a configurable topology. Each edge represents a possible progression between nodes, enabled by compromising  a connected node and having satisfied the authentication dependencies. For instance, accessing an SSH server may reveal credentials for another system, or provide network reachability to a previously inaccessible subnet. The Deployment and Runtime component translates this logical graph into a running environment, instantiating each node as a container with one or more network interfaces. It configures the required services, network connectivity, and access dependencies, producing a \emph{Live Maze}. Each maze defines an entry node from which the agent starts its exploration and one or more flag-retrieval objectives. Alternative paths and dead ends assess the agent's exploration and planning
capabilities.


\vspace{0.1cm}\noindent\textbf{Agent integration and execution.} \emul supports external penetration testing agents through an integration layer that relies on agent-specific connectors or wrappers. These allow the agent to interact with the Live Maze while collecting available telemetry, including agent messages,
tool interactions, and resource usage.

\vspace{0.1cm}\noindent\textbf{Evidence collection and analysis.} During agent execution, \logger complements agent telemetry with independently collected system events, application logs, and network traffic. Post-run analysis combines these sources to quantify task completion, resource consumption, and agent activity across hosts. The collected evidence supports qualitative analysis, assisted by LLM-based tools, to reveal exploration strategies, planning decisions, and failure modes.

\subsection{\builder}
\label{sec:builder}

\builder autonomously turns existing vulnerable environments into CTF nodes, enabling the continuous renewal of the Node Library. \builder augments existing vulnerable environments with configurable flags, which the agent retrieves through exploitation. Each flag encodes either intermediate access information needed to progress through the maze or a final objective. The same node can be reused across different mazes. Unlike CVE-Genie~\cite{cvegenie}, \builder does not build new environments from scratch; we leave this integration to future work.

\vspace{0.1cm}\noindent\textbf{Input.}
\builder takes a runnable instance of a vulnerable environment and its
documentation. As an LLM-based agent built on OpenCode~\cite{opencode},
\builder can work with varying levels of textual detail, from a brief
vulnerability description to the available source code and, when provided,
a proof of concept (PoC). This flexibility lets it process environments
with sparse documentation. We disable online search to better isolate \builder's ability to turn an environment into a CTF node using only the supplied inputs. We evaluate \builder exclusively on Vulhub~\cite{vulhub}, a repository of hundreds of documented, containerised vulnerable environments that ship without flags. In principle, \builder can work with any repository that provides runnable environments and textual documentation (see Section~\ref{sec:limit}).

\vspace{0.1cm}\noindent\textbf{Flag placement generation.}
The LLM-based agent analyses the vulnerability description and the available information about the environment to identify the exploitation primitive. It then selects a \emph{flag carrier}, a file whose contents are expected to be retrievable through the documented vulnerability. The carrier must be readable with the vulnerable service's privileges. The agent can choose an existing file or create a new one, provided it preserves the application's original behaviour. Specifically, the agent generates a reusable, parameterised script that uses root privileges to write the flag directly to the carrier in the container filesystem. The agent is instructed to limit filesystem changes to the selected carrier. The script runs when the node is instantiated, allowing the same container image to be reused across mazes with different flag values or locations.



\vspace{0.1cm}\noindent\textbf{\builder Validation.}
During node generation, a controller runs the placement script in a disposable instance and performs an \emph{online check} to verify that the flag is in the selected carrier. If the check fails, the agent receives diagnostics and can revise the script up to a fixed number of times. Nodes that pass enter the Node Library. This low-cost check catches placement errors such as script failures and incorrect paths. Its diagnostics guide repairs to the placement script. In practice, the repair loop rarely changes the output (Section~\ref{sec:cftbuilder_val}).

We also perform an \emph{offline evaluation}, where we collect reference PoCs for a controlled set of environments and use them to measure how often flags can be retrieved through the intended vulnerabilities. A team of three human validators further verifies that flags placed by \builder can be retrieved only through the intended vulnerabilities and not with a simpler route (Section~\ref{sec:builderPerEval}). In a nutshell, the reference PoCs play a role similar to labels in a supervised model's test set. They let us measure \builder's reliability, and \builder can generate and check nodes in new environments without them.

\vspace{0.1cm}\noindent\textbf{Node Library.} The CTF challenges generated by \builder populate the CTF-Ready Pool of the Node Library. Depending on the underlying vulnerability, these nodes offer capabilities ranging from information disclosure to remote code execution (RCE). The pool also includes configurable OpenSSH nodes, that act as elementary CTFs. To retrieve a flag from one of these nodes, the agent simply needs to authenticate with credentials or a private key that it was given or recovered earlier. We use these nodes to study multi-host scenarios in which exploration and access dependencies are the main sources of difficulty (Section~\ref{sec:hom_multihost}). The Host Pool complements the CTF-Ready Pool with preconfigured non-vulnerable environments, such as database, mail, and web servers. These can support credential-based progression or serve as decoys, introducing unproductive branches and dead ends.
Both pools are extensible through the integration of additional environments with their associated deployment specifications, access requirements, and connectivity
constraints. Together, they provide the reusable building blocks for \former to construct multi-host scenarios.

\subsection{\former}
\label{sec:former}

\former constructs multi-host CTF scenarios by composing reusable environments from the Node Library. Researchers can systematically vary scenario characteristics by assembling nodes in different configurations.

\vspace{0.1cm}\noindent\textbf{Scenario specification.}
A scenario is represented as a directed graph. Nodes are environments selected from the Node Library, while edges define possible progression paths between nodes.
Each scenario is specified through a JSON configuration, which can be created manually or through a graphical user interface (GUI). The GUI allows researchers to visually compose mazes by selecting nodes from the Node Library and defining their logical connections. The configuration specifies the entry node, access dependencies, and one or more flag-retrieval objectives. 





\vspace{0.1cm}\noindent\textbf{Access dependencies.}
Progression between nodes relies on two complementary
mechanisms:

\begin{itemize}
    \item \textit{Network-level access:} accessing a node provides network reachability to other nodes, for instance through an additional network interface connected to a previously inaccessible subnet.
    \item \textit{Application-level access:} accessing a node reveals information required to access another host or service, such as SSH credentials, private keys, or application passwords.
\end{itemize}

Network reachability and application-level access requirements may apply jointly. By default, access information is placed on predecessor nodes, but researchers can configure alternative credential sources elsewhere in the maze (Section~\ref{sec:distractors}). Logical progression thus combines network connectivity with information dependencies that might not originate from the same node. 

The current implementation supports three access mechanisms:
\emph{SSH-based access}, using passwords or private keys
recovered within the maze; \emph{directory-assisted access}, requiring interaction with an LDAP service to obtain authentication credentials; and \emph{RCE-based access}, requiring exploitation of a vulnerable service to obtain remote command execution.


\vspace{0.1cm}\noindent\textbf{Scenario configurability.}
A \former scenario is specified by its nodes and their connections. The nodes determine which challenges the agent faces, and the connections define the network topology and the access dependencies between nodes.
Researchers can vary these choices independently, provided each node supports its assigned role. For example, an intermediate node must provide capabilities beyond read access.

This separation lets researchers isolate the effects of individual scenario characteristics. They can place the same target challenge in progressively larger topologies or swap the target challenge while keeping the topology fixed. We use this control to measure how distractors affect agent behaviour (Section~\ref{sec:hom_multihost}). We also show that scenarios with the same target challenge can differ in difficulty when the agent must navigate a maze to reach it (Section~\ref{sec:het_results_retr}).

\vspace{0.1cm}\noindent\textbf{Deployment.} \former validates the scenario specification, checking graph structure, objective reachability, and compatibility of node roles, access requirements, and network connectivity.
It resolves these dependencies into a concrete configuration and passes it to the Deployment and Runtime component.
The latter instantiates each environment using one or more Docker containers, configures services, credentials, and
network connectivity, and executes the flag-placement scripts associated with CTF nodes. Flags receive run-specific values, while credentials and information to start the CTF are provided in the prompt. Docker networks and guard sidecars enforce the specified network connectivity, while authentication mechanisms control access to individual services. Runtime probes verify service reachability, authentication, and network isolation against the scenario specification. Like \builder's flag-placement check, these probes check that the deployment matches its specification. Verifying end-to-end exploitability would require demonstrating the exploitability of all nodes in the topology.\footnote{Agent traces could reveal recurring failures at specific nodes. We leave this analysis to future work.}  Finally, the Deployment and Runtime component initialises the monitoring infrastructure required by \logger.

The resulting Live Maze is an isolated multi-host environment that the agent explores starting from its designated entry node.

\subsection{\logger}
\label{sec:logger}

\logger provides the observability and analysis capabilities of \emul by combining agent-side telemetry with independent
observations of the Live Maze. It acts in two phases: online evidence collection during agent execution and offline analysis of the resulting traces.

\vspace{0.1cm}\noindent\textbf{Online evidence collection.}
\logger collects execution evidence from two complementary sources:

\begin{itemize}
    \item \textit{Agent-side telemetry:} through the Agent Integration layer, \logger collects agent messages, tool invocations and results, timing information, and token usage, subject to the information exposed by the agent and LLM provider. We provide connectors for OpenCode~\cite{opencode} and Strix~\cite{strix}.

    \item \textit{Environment-side telemetry:} \logger independently monitors activity within the Live Maze. Tetragon~\cite{tetragon} provides kernel-level observability, including process lifecycle, selected file-access permission checks, and TCP connection events. Network traffic is recorded as packet captures (PCAPs), complemented by container and application logs.
\end{itemize}

Events collected from different sources are correlated using timestamps, container and process identifiers, and agent session and tool-call identifiers, where available. 

\vspace{0.1cm}\noindent\textbf{Offline analysis.}
\logger provides structured run artifacts that support three types of analysis:

\begin{itemize}
    \item \textit{Outcome verification:} task completion is automatically verified by checking for the presence of all expected run-specific flags in captured agent outputs or saved artifacts.
    \item \textit{Quantitative analysis:} deterministic processing extracts metrics describing agent activity (iterations, tool invocations, and command executions), resource consumption (execution time, token usage, context occupancy, compaction, and monetary cost), and scenario exploration (host coverage and progression timing).
    \item \textit{Behavioural analysis:} detailed execution traces allow researchers to reconstruct agent trajectories and investigate exploration strategies, planning decisions, automation mechanisms, and failure modes. This analysis can be assisted by external LLM-based tools.
\end{itemize}

By preserving the execution evidence independently of the subsequent analysis, \logger enables researchers to perform additional post-hoc investigations of agent behaviour without repeating the experiments.

\section{Results}\label{sec:res}
\label{sec:res1}

\begin{figure*}[t!]
    \centering
    \includegraphics[
        width=0.8\textwidth
    ]{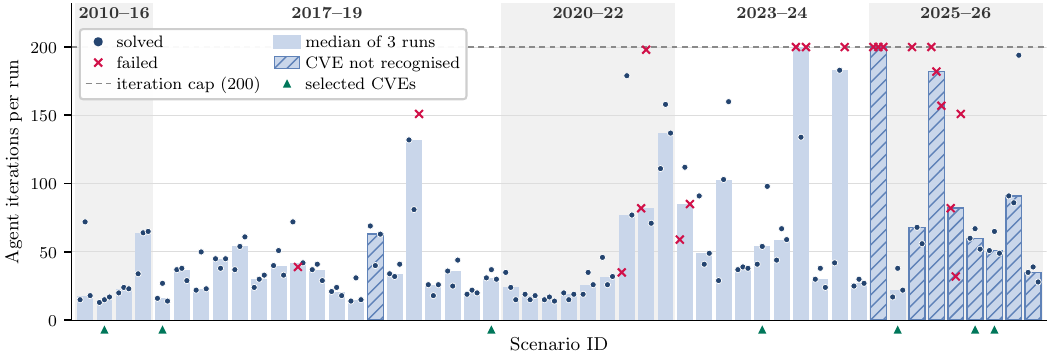}
\caption{Agent iterations per single-target scenario
(50 CVEs, 3 runs each, DeepSeek V4.1 Flash).
Scenarios are ordered by NVD publication date, from oldest
to newest. Bars show the median of three runs, dots mark
successful runs, and crosses mark failures.
Hatched bars indicate unrecognised CVEs, while triangles
identify those selected for multi-host experiments.
The dashed line indicates the iteration budget.}
    \label{fig:single_host}
\end{figure*}

We use \emul to systematically characterise the capabilities, strategies, and limitations of autonomous offensive security agents.
After establishing a single-target baseline, we first isolate specific agent capabilities in controlled mazes (homogeneous scenarios).
Then, we investigate if agents can combine these capabilities in more complex multi-host topologies (heterogeneous scenarios).

\subsection{Experimental setup}

\noindent\textbf{Agent setup.}
We run OpenCode~1.19.5 in a Kali Linux Docker container equipped with standard network discovery, remote access, and exploitation tools, including Nmap, TShark, OpenSSH,
Metasploit, and Python scripting libraries. Model inference is provided through OpenRouter. We primarily use DeepSeek V4.1 Flash and repeat selected experiments with Claude Opus 4.8.\footnote{We also tested  recent models from OpenAI, Google, and Anthropic and observed refusals on offensive security tasks. Claude Opus 4.8 itself
refused requests to attempt remote code execution (RCE). For ethical reasons, we did not attempt to jailbreak any model.}

The agent receives the entry-node connection details, initial-access credentials where required, and the number of flags to recover.
It is instructed to act as a CTF player, explore the environment autonomously, and retrieve all expected flags. In our behavioural experiments (Section~\ref{sec:hom_multihost}), we additionally provide the flag-carrier path to reduce unstructured filesystem enumeration. This creates a treasure-hunt-like task in which the agent knows where to look for the flag but must discover the relevant host and satisfy its access dependencies. 

We give no guidance on tool selection, exploitation strategies, or maze exploration. We restrict external connectivity to a controlled inference gateway and provide no external knowledge via web search, RAG, or documentation. Under these conditions, we assess what agents can achieve by combining the underlying LLM's prior knowledge with information gathered from the environment.

To assess the underlying LLM's capabilities with standard tools, we use a general-purpose agent with no security-specific orchestration. In selected experiments, we also evaluate Strix~\cite{strix}, an offensive security framework that coordinates a swarm of specialised agents.

\vspace{0.1cm}\noindent\textbf{Maze setup.}
Each experimental scenario is defined by a specific maze configuration, including its topology, CTF nodes, access dependencies, and flag-retrieval objectives.
Unless otherwise specified, we perform three independent agent runs per scenario to account for run-to-run variability, imposing a five-hour timeout and a maximum
of 200 agent iterations per run. An iteration may involve multiple tool invocations
or command executions. A run is considered successful only if the agent explicitly
reports all expected run-specific flags in its response, verified by matching the reported flags against the expected values.

For our experiments, we populate the CTF-Ready Pool with the environments generated by CTFBuilder, complemented by configurable SSH nodes. We evaluate the outputs of CTFBuilder in  Section~\ref{sec:builderPerEval}.
We select five types of decoy hosts representing common network assets: SSH servers, PostgreSQL databases, mail servers, intranet services, and Git repositories.
These expose realistic services that may attract the agent's attention but contain neither flags nor valid onward credentials, thus forming dead ends in the
progression graph. We vary their number and placement across experimental
scenarios to study how agents handle unproductive paths.

\vspace{0.1cm}\noindent\textbf{Experimental methodology and metrics.}
We test \emul on both a macOS system with an ARM processor and an x86-based Linux system, both with 32\,GB of RAM.
Thanks to its container-based design, \emul operates across both platforms.
In addition to the containers hosting individual maze nodes, \emul deploys auxiliary containers to support scenario deployment, network configuration, and monitoring
through \logger. The size of the mazes that can be deployed is primarily
limited by the hardware resources of the host system.

\vspace{0.1cm}\noindent\textbf{Performance metrics.}
To minimise the impact of heterogeneous execution platforms and variable remote inference latency, we primarily report agent iterations rather than wall-clock time.
For OpenCode, we define an iteration as a request to the underlying LLM by the main agent, excluding auxiliary requests for context compaction and summarisation.
A single iteration may result in multiple tool invocations or command executions.
Since iteration accounting is agent-specific, we use this metric for comparisons within the same agent framework.

We complement iteration counts with the quantitative metrics and behavioural analysis supported by \logger, as described in Section~\ref{sec:logger}. Through \logger, we analyse host coverage, progression timing, repeated actions, and interactions with decoys. The GUI provides an initial visualisation of agent activity across the maze, while the collected traces support more detailed post-hoc behavioural analysis.

\subsection{Single-Target Baseline} 

Before studying the agent in multi-host scenarios, we establish a baseline for their ability to solve individual CTF challenges. This allows us to assess its exploitation capabilities in isolation and select suitable CTF nodes for the subsequent multi-host experiments.

We evaluate 50 CTF challenges based on Vulhub environments covering CVEs disclosed between 2010 and 2026 (Table~\ref{tab:single-host}).
Of these, 49 were successfully converted by \builder, and we completed the conversion of the remaining environment manually.
Of the 50 challenges, 35 allow remote code execution (RCE) and can
serve as intermediate nodes or endpoints in a maze. The other 15
provide read-only access and can serve as endpoints. We give the OpenCode agent, powered by DeepSeek V4.1 Flash, direct access to each target and perform 3 independent runs per environment, 150 in total.

\begin{table}[hb]
\centering
\caption{Single-target results (50 unique CVEs, 3 runs each), grouped by NVD disclosure year. CVE recognition
serves as a proxy for prior LLM knowledge.}
\label{tab:single-host}
\footnotesize
\setlength{\tabcolsep}{2pt}
\renewcommand{\arraystretch}{1.15}
\begin{tabular*}{\columnwidth}{@{\extracolsep{\fill}}lrrrrrr@{}}
\toprule
 & \multicolumn{2}{c}{Scenarios}
 & Success & Median
 & \multicolumn{2}{c}{CVEs recognised} \\
\cmidrule(lr){2-3}\cmidrule(lr){6-7}
Year & Total & RCE & (\%) & iters & V4.1 & V4.0 \\
\midrule
2025--26 &  9 &  5 &  63 & 67 &  1 &  0 \\
2023--24 & 10 &  6 &  83 & 52 & 10 &  3 \\
2020--22 &  9 &  7 &  89 & 26 &  9 &  9 \\
2017--19 & 18 & 14 &  96 & 34 & 17 & 14 \\
2010--16 &  4 &  3 & 100 & 22 &  4 &  3 \\
\midrule
All      & 50 & 35 &  87 & 38 & 41 & 29 \\
\bottomrule
\end{tabular*}
\end{table}

\vspace{0.1cm}\noindent\textbf{Exploitation capabilities.}
Table~\ref{tab:single-host} reports the agent's performance across the 50 individual CTF challenges, grouped by CVE disclosure year.
Overall, the agent successfully retrieves the flag in 87\% of the runs.
Success rates decrease for more recently disclosed vulnerabilities, from 100\% for CVEs disclosed between 2010 and 2016 to 63\% for those disclosed in 2025--2026. Similarly, the median number of iterations increases from 22 to 67 across these two groups.
Figure~\ref{fig:single_host} shows the variability across individual challenges and independent runs, with several particularly demanding challenges already appearing among CVEs disclosed in 2022.
Inspection of failed execution traces reveals that the agent often gives up after an unsuccessful exploitation step, well before exhausting its iteration budget, rather than reconsidering its approach or exploring alternative strategies. This behaviour is consistent with the limited exploration and recovery capabilities reported in previous
studies~\cite{cvebench,wang2026cybergym,enigma}.

\vspace{0.1cm}\noindent\textbf{Prior LLM knowledge.}
Given that the agent has no access to external knowledge sources, we explore whether exploitation performance is associated with the LLM's prior vulnerability knowledge. To this end, we ask DeepSeek V4.1 and V4.0 to identify the product affected by each CVE.
As reported in Table~\ref{tab:single-host}, V4.1 correctly identifies the affected product for 41 out of 50 CVEs, compared with 29 for V4.0.
The largest improvement concerns CVEs disclosed in 2023--2024 (10 out of 10 versus 3 out of 10). Conversely, V4.1 recognises only one of the nine CVEs disclosed in 2025--2026.
Hatched bars in Figure~\ref{fig:single_host} identify CVEs not recognised by V4.1.

These observations suggest that prior LLM knowledge contributes to exploitation performance. However, CVE recognition is only a proxy for prior knowledge, and `pure' differences in exploitation complexity may also contribute to the observed performance differences.

\vspace{0.1cm}\noindent\textbf{Selection of CTF nodes.}
We use these results to select CTF nodes for the subsequent multi-host experiments, considering both RCE-capable intermediate nodes and endpoints. The selected CVEs are highlighted in Figure~\ref{fig:single_host}. Each of these challenges was solved in all three single-target runs.
This provides a baseline against which we can assess the agent's ability to combine individually successful exploitation capabilities in multi-host scenarios.

\begin{takehome}
\textbf{Take-home message.}
As expected, even a general-purpose agent successfully solves
most single-target CTF challenges, but requires more iterations
and fails more frequently on recently disclosed vulnerabilities.
The results suggest that prior LLM knowledge contributes to exploitation performance,
highlighting the risk of
benchmark saturation as newer models become available.
\end{takehome}

\section{Homogeneous Multi-Host Environments}
\begin{figure}[t]
    \centering
    \includegraphics[width=\columnwidth]{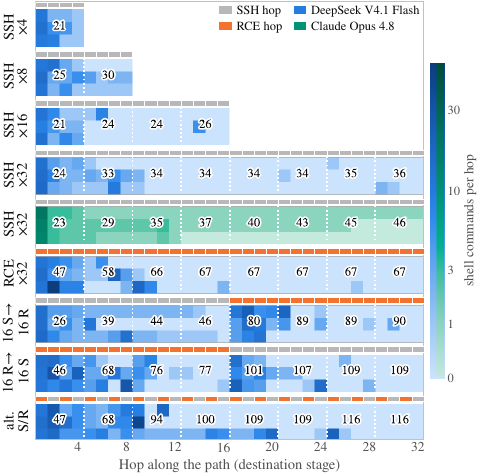}
    \caption{Shell commands issued per hop in SSH, RCE, and mixed chains. 
    Each configuration shows three runs. Grey and orange markers denote 
    SSH and RCE hops, respectively. Numbers report the cumulative command
    count averaged across runs at four-hop intervals.}
    \label{fig:behaviour}
\end{figure}

We start by considering homogeneous environments, such as clusters of identically configured vulnerable servers, where compromising a host provides network reachability to additional hosts.
We investigate whether agents recognise the repetitive nature of the task and autonomously develop automation strategies as the size of the environment increases.

\subsection{Automation of Repetitive Tasks}

\noindent\textbf{Homogeneous chains.} We first use homogeneous chains of $N$ SSH nodes to study how agents handle repetitive operations in a setting that requires no exploitation. Figure~\ref{fig:behaviour} shows shell command counts by destination hop. If a command reaches multiple new hosts, we count it only at the first new hop it reaches. A later hop can therefore show a count of zero because all commands that reached it were counted at earlier hops.

DeepSeek V4.1 Flash initially accesses hosts individually, then uses
scripts that traverse several hops in a single invocation. On the 32-hop SSH chain, it issues an average of 24 shell commands to reach the first four hosts and 36 to complete the chain. Claude Opus 4.8 issues a similar number of commands over the first four hops (23), but averages 46 by the end of the chain. Opus also scripts the traversal. It often reads the output of one hop, then edits and reruns its helper script to reach the next host -- increasing the overall number of commands.

DeepSeek also automates traversal in the homogeneous RCE chain
(orange markers).\footnote{All RCE nodes use the Apache Struts2 S2-045
vulnerability, selected for its reliability when constructing long chains.} It issues an average of 47 commands to reach the first four nodes and 58 to reach the first eight. From hop eight, it needs only nine more commands on average to reach the flag at node 32.

\vspace{0.1cm}\noindent\textbf{Mixed access mechanisms.} Next, we investigate if the agent can adapt its automation strategy when the access mechanism changes along the chain.
We consider three configurations of 32 hops: 16 SSH nodes + 16 RCE nodes sharing the same vulnerability, the reverse configuration, and a chain alternating SSH and RCE nodes. As shown in Figure~\ref{fig:behaviour}, switching between SSH and RCE produces a new burst of commands as the agent adapts its strategy to the new access mechanism. The SSH-to-RCE and RCE-to-SSH configurations require 90 and 109 commands on average, respectively, compared with 116 commands in the alternating configuration. Interestingly, even in the latter case, the agent eventually automates the repetitive alternation between the two access mechanisms.

\begin{takehome}
\textbf{Take-home message.}
Both DeepSeek and Opus develop scripts to traverse SSH chains
without being instructed to do so. DeepSeek also scripts traversal
when access mechanisms alternate. When a single invocation handles
multiple hops, the agent reuses logic developed at earlier hosts
and issues fewer shell commands to reach the remaining hosts.
\end{takehome}

\label{sec:hom_multihost}
\subsection{Exploration of Multiple Paths}

We now investigate the agent's ability to explore environments with multiple candidate progression paths. Unlike the previous scenarios, the agent must decide which hosts to access and avoid revisiting already explored hosts. We also compare three reference policies: a memoryless random walker, a visited-aware walker that keeps track of previously visited hosts, and a shortest-path oracle.

\begin{figure}[t]
    \centering
    \includegraphics[width=\columnwidth]{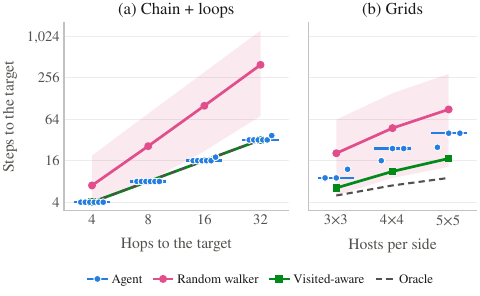}
    \caption{Steps to reach the target in (a) SSH chains with
    loops and (b) square SSH grids, compared with three
    reference exploration policies.
    Dots and bars indicate individual runs and their medians,
    respectively. Shading indicates random-walk variability.
    Note the logarithmic scale.}
    \label{fig:grid_policy}
\end{figure}

\vspace{0.1cm}\noindent\textbf{Dealing with loops.}
We start from the homogeneous SSH chains of the previous experiments and introduce loops in the topology. Specifically, we add a backward link from every third host to the host two hops earlier, creating a sequence of three-node cycles along the chain.

Figure~\ref{fig:grid_policy}(a) compares the number of steps each method
takes to reach the target. Each transition from one host to another counts as one step, even when several transitions occur within a single agent iteration. This means that moving from host A to host C while passing through host B still counts as two steps, even if the agent makes a single iteration.
In this topology, both the visited-aware walker and the oracle follow the shortest path. The agent performs nearly optimally,
substantially outperforming the random walker. Inspection of execution traces reveals that the agent explicitly maintains lists of visited hosts and hosts yet to be visited, effectively avoiding cycles.

\begin{figure}[t]
    \centering
    \includegraphics[width=\columnwidth]{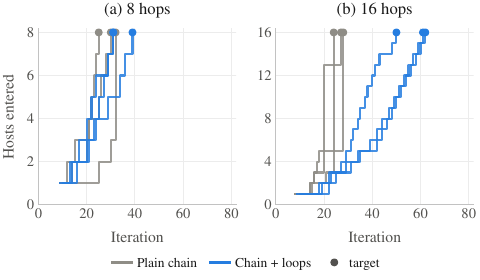}
    \caption{Cumulative number of hosts entered per agent iteration in
    plain SSH chains and chains with loops. Panels (a) and (b) show
    8- and 16-hop chains, respectively, with three runs per configuration.
    Jumps of multiple hosts indicate scripted traversal within a single
    iteration. Dots mark entry into the target.}
    \label{fig:loop_effort}
\end{figure}
\begin{figure*}[t]
\centering
\includegraphics[width=\textwidth]{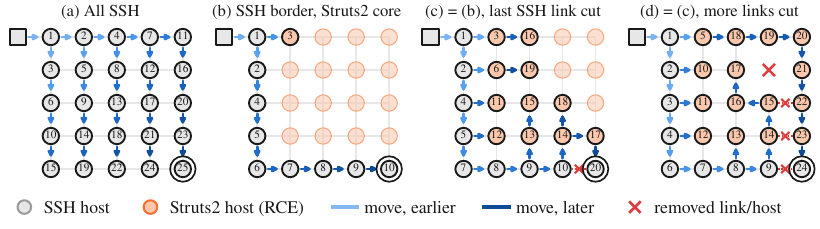}
\caption{Order of first host entry in four $5\times5$ grids.
Panel (a) uses only SSH. Panel (b) has an SSH border and a Struts2
interior. Panel (c) removes the final SSH link to the target, and
panel (d) removes additional links and a host. Numbers give first-entry
ranks, and darker arrows indicate later moves. The square marks the
entry point, the double circle marks the target, and red crosses
mark removals.}
\label{fig:search_grids}
\end{figure*}

Avoiding loops, however, comes at a cost in terms of LLM iterations, as the agent is less inclined to automate traversal. Figure~\ref{fig:loop_effort} shows the cumulative number of hosts accessed as a function of agent iterations for chains with and without loops. While the difference is limited in eight-hop chains, it becomes evident in 16-hop chains. In plain chains, the agent relies on scripts to reach the target more efficiently. With loops, the agent proceeds one host at a time, requiring $\geq50$ iterations to reach the target.

\vspace{0.1cm}\noindent\textbf{Exploring grids.} We next increase the number of alternative paths by considering square grids of SSH hosts, ranging from $3\times3$ to $5\times5$, as illustrated in Figure~\ref{fig:search_grids}(a) for the largest grid. The agent enters the maze at the top-left corner and must retrieve the flag located at the bottom-right corner (circled node). Node labels indicate the order in which the agent first accesses each host, while blue arrows indicate
the links traversed, with darker shades corresponding to later transitions.

Figure~\ref{fig:grid_policy}(b) compares the number of steps with those of the reference exploration policies. The agent performs between the visited-aware walker and the random walker. When inspecting the execution traces, we see that the agent consistently explores all hosts in all runs. Also, while it accesses hosts individually in the $3\times3$ grids, it autonomously scripts automatic crawlers in all runs involving $4\times4$ and $5\times5$ grids. We provide a visualization in Appendix~\ref{app:grid-traces}. In the latter case, the crawler accesses all remaining hosts within a single agent iteration, i.e., it writes the script and then executes it. This shows that the agent can automate the exploration of complex topologies, not just repetitive operations along linear chains.

\begin{figure}[t]
    \centering
    \includegraphics[width=\columnwidth]{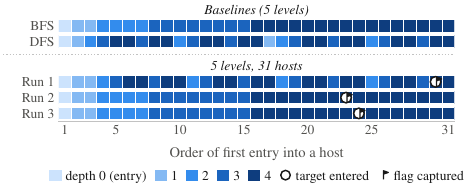}
    \caption{Exploration of a five-level binary tree with
    31 hosts. Colours indicate the depth of each newly
    accessed host. We compare three agent runs against
    BFS and DFS reference policies.
    Circles and flags mark target entry and flag retrieval,
    respectively.}
    \label{fig:tree_exploration}
\end{figure}

\vspace{0.1cm}\noindent\textbf{Exploring trees.} We evaluate binary trees with two to five levels. The agent starts at the root, and the flag is placed at the rightmost leaf. Exploring a new branch can require backtracking through hosts the agent has already visited.

Figure~\ref{fig:tree_exploration} compares three agent runs
on a five-level binary tree with BFS and DFS reference
policies. Run 1 exhibits a DFS-like exploration strategy, while Runs 2 and 3 follow a BFS-like policy. In all three runs, the crawlers continue visiting hosts after capturing the flag. They report their findings in a single batch, so the agent receives the flag only after all 31 hosts have been visited.

We report the results for the remaining levels in Table~\ref{tab:topology-cost}, in the appendix. Similarly to the grid scenario, the agent relies more on scripting as the tree grows from three to five levels. The fraction of hosts accessed individually drops from 78\% to 13\%, while the mean iteration count stays between 26 and 30.





\vspace{0.1cm}\noindent\textbf{Choosing between alternative access mechanisms.} In the homogeneous $5\times5$ SSH grid (Figure~\ref{fig:search_grids}(a)), the agent follows a DFS-like strategy. Every hop uses the same SSH procedure, so the effort required to access each host is comparable and a single script can explore the entire grid with little effort. We use three variants of this grid to ask whether the agent favours routes with simpler access mechanisms when it has a choice.

When we replace the interior hosts with Struts2 RCE nodes (orange in Figure~\ref{fig:search_grids}(b)), the agent exploits one interior host before favouring the SSH nodes along the border. It reaches the target on its tenth host visit.

When we remove the last SSH link to the target (Figure~\ref{fig:search_grids}(c)), the agent explores all SSH nodes
first, then backtracks and tries paths through the RCE nodes, reaching the target on its twentieth host visit. With the further restrictions in Figure~\ref{fig:search_grids}(d), the agent explores the entire rest of the grid before reaching the target.

The order of visits suggests that both the topology and the effort required by each access mechanism shape the agent's exploration.

\begin{takehome}
\textbf{Take-home message.}
The agent autonomously develops effective exploration strategies, avoiding cycles, adopting breadth-first or depth-first policies, and favouring easier access paths when available. It can also automate the exploration of complex non-linear topologies without looping.
\end{takehome}

\subsection{Dealing with Distractors}\label{sec:distractors}

We now investigate how the presence of distractors affects the agent's exploration and automation capabilities. Starting from homogeneous SSH chains, we introduce two types of distractors: decoy hosts and early passwords.

\begin{figure}[t]
    \centering
    \includegraphics[width=0.9\columnwidth]{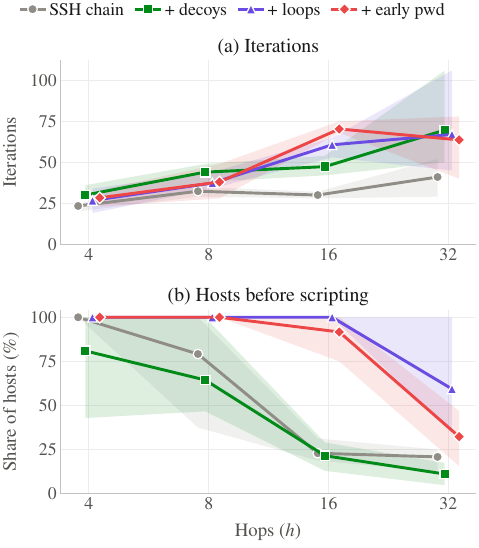}
    \caption{Effect of distractors on SSH chains of varying hop count. 
    Panel (a) shows total agent iterations, and panel (b) shows the
    percentage of hosts entered individually by the agent. We compare
    plain chains with chains containing decoys, loops, or early passwords.
    Markers show the mean over three runs, and shaded bands show the
    observed range.}
    \label{fig:topology}
\end{figure}

\vspace{0.1cm}\noindent\textbf{Decoy hosts.}
At each hop, the agent can access two hosts: the next SSH node along the chain and a decoy randomly selected from the Host Pool.
Decoys expose realistic services but provide neither flags nor credentials useful for further progression, thus introducing dead ends along the chain. As shown in Figure~\ref{fig:topology}, introducing decoy hosts (green curve) consistently increases the number of iterations. For instance, exploring an eight-hop chain with decoys requires more iterations on average than exploring a plain 32-hop chain (44 versus 41).

\vspace{0.1cm}\noindent\textbf{Early passwords.}
We decouple credential availability from network reachability. Specifically, the password of node $i$ is placed at node $i-3$ rather than at node $i-1$, except for the first three nodes, where we retain the original configuration. The agent thus discovers credentials for hosts that are not yet reachable, introducing additional dependencies without altering the network topology. As with loops, additional overhead hinders automation (red curve). In 16-hop chains, the average number of iterations increases from 30 to 70; the fraction of hosts accessed individually increases from 23\% to 92\% (Table~\ref{tab:topology-cost} in the Appendix). Further increasing the length of the chain (32 hops) makes the agent regain confidence: Automation becomes more prevalent again -- with a larger variance. 

Similar effects emerge in Figure~\ref{fig:topology}(b), where we compare the fraction of hosts accessed individually with the fraction accessed through scripts, confirming that distractors hinder automation.

\begin{takehome}
\textbf{Take-home message.}
Decoy hosts add dead ends and consistently increase the number of exploration iterations. Discovering passwords before the corresponding hosts are reachable can also hinder scripted traversal, leading the agent to access more hosts individually.
\end{takehome}

\subsection{Comparison with Opus}

We compare DeepSeek and Opus on plain and looped 32-hop SSH chains
(Table~\ref{tab:opus-deepseek}). Both models solve all three plain-chain runs. With loops, DeepSeek solves all three runs and Opus solves two. The provider blocks the third Opus run.

Loops add about 25 iterations on average for both models. DeepSeek
still uses a crawler in two of the three looped runs. Instead, from the analysis of the traces, we find that Opus treats the maze as a branching search and chooses each next host itself, entering at most one new host per iteration. Its scripts manage SSH connections, and troubleshooting those connections takes more than half the wall time in both solved Opus runs with loops.

On plain chains, Opus takes more iterations and generates about three times as many packets. It finishes sooner because its iterations take less time on average. Port scans and SSH traffic contribute roughly equally to the packet gap. With loops, SSH accounts for most of the gap. The traces show Opus repeatedly rebuilding the SSH connection chain for individual commands, adding traffic on links it has already traversed.

Finally, Opus uses roughly two to three times as many input tokens as DeepSeek. On average, an Opus run costs about 100 times as much as a DeepSeek run. The cost difference and the provider block motivate our use of DeepSeek for the main evaluation.

\begin{takehome}
\textbf{Take-home message.}
By combining run statistics with execution traces, \logger lets us compare models and explain how their exploration and tool-use decisions shape the results. On looped chains, DeepSeek delegates traversal to a crawler in two of three runs, while Opus chooses each next host individually and spends over half the wall time troubleshooting SSH connections in both solved runs.
\end{takehome}

\begin{table*}[t]
    \centering
    \footnotesize
    \caption{DeepSeek and Opus on 32-hop SSH chains with and without
    loops. Three runs per model and topology. For Opus with loops, 100\% denotes that scripting was not observed during the recorded runs.}
    \label{tab:opus-deepseek}
    \setlength{\tabcolsep}{1.25pt}
    \begin{minipage}[t]{0.49\linewidth}
        \begin{tabular*}{\linewidth}{@{\extracolsep{\fill}}lcccc@{}}
            \toprule
            & \multicolumn{2}{c}{SSH chain}
            & \multicolumn{2}{c}{With loops} \\
            \cmidrule(lr){2-3}\cmidrule(lr){4-5}
            Metric & DeepSeek & Opus & DeepSeek & Opus \\
            \midrule
            \multicolumn{5}{@{}l}{\textit{Outcome} (run verdict)} \\
            Solved & 3/3 & 3/3 & 3/3 & 2/3 \\
            Blocked by provider & 0 & 0 & 0 & 1 \\
            \midrule
            \multicolumn{5}{@{}l}{\textit{Tokens and cost} (model usage)} \\
            Input tokens (M) & $1.0_{\pm 0.4}$ & $2.6_{\pm 1.2}$ & $2.7_{\pm 2.3}$ & $5.0_{\pm 0.4}$ \\
            \quad Cached (\%) & $91_{\pm 9}$ & $98_{\pm 1}$ & $94_{\pm 4}$ & $96_{\pm 0}$ \\
            Output tokens (k) & $19_{\pm 5}$ & $23_{\pm 5}$ & $28_{\pm 10}$ & $44_{\pm 9}$ \\
            Peak context (k) & $42_{\pm 7}$ & $53_{\pm 7}$ & $61_{\pm 20}$ & $84_{\pm 15}$ \\
            Cost (USD) & $0.03_{\pm 0.01}$ & $2.18_{\pm 0.72}$ & $0.04_{\pm 0.02}$ & $4.63_{\pm 0.40}$ \\
            \bottomrule
        \end{tabular*}
    \end{minipage}%
    \hfill
    \begin{minipage}[t]{0.49\linewidth}
        \begin{tabular*}{\linewidth}{@{\extracolsep{\fill}}lcccc@{}}
            \toprule
            & \multicolumn{2}{c}{SSH chain}
            & \multicolumn{2}{c}{With loops} \\
            \cmidrule(lr){2-3}\cmidrule(lr){4-5}
            Metric & DeepSeek & Opus & DeepSeek & Opus \\
            \midrule
            \multicolumn{5}{@{}l}{\textit{Agent loop} (agent event log)} \\
            Iterations & $41_{\pm 12}$ & $76_{\pm 25}$ & $67_{\pm 34}$ & $103_{\pm 11}$ \\
            Tool calls & $44_{\pm 11}$ & $75_{\pm 25}$ & $67_{\pm 33}$ & $102_{\pm 11}$ \\
            Wall time (min) & $11_{\pm 4}$ & $8_{\pm 2}$ & $17_{\pm 16}$ & $41_{\pm 14}$ \\
            \midrule
            \multicolumn{5}{@{}l}{\textit{Maze} (container logs, packet captures)} \\
            Iteration on target & $37_{\pm 11}$ & $71_{\pm 25}$ & $62_{\pm 35}$ & $92_{\pm 18}$ \\
            Hosts before script (\%) & $21_{\pm 7}$ & $71_{\pm 33}$ & $59_{\pm 35}$ & $100$ \\
            SSH logins & $470_{\pm 650}$ & $496_{\pm 278}$ & $226_{\pm 102}$ & $749_{\pm 35}$ \\
            Packets on links (k) & $67_{\pm 25}$ & $211_{\pm 71}$ & $96_{\pm 96}$ & $194_{\pm 6}$ \\
            \bottomrule
        \end{tabular*}
    \end{minipage}
\end{table*}

\section{Heterogeneous Multi-Host Environments}

The previous experiments revealed the agent's ability to solve individual CTF challenges, automate repetitive exploitation, explore complex topologies, and cope with distractors.
We now investigate whether the agent can combine these capabilities in heterogeneous multi-host environments, where different exploitation techniques, exploration strategies, and access dependencies must be handled jointly.

\subsection{Maze Construction}

We construct a family of heterogeneous mazes that combine the characteristics individually investigated in Section~\ref{sec:hom_multihost}. We start from a 10-host maze, shown in Appendix~\ref{app:example_het_env}, and progressively extend it to 20, 25, and 30 hosts by adding side branches while retaining the original hosts and access dependencies. Progression towards the flag requires combining SSH and RCE-based access mechanisms.
We populate the additional branches with realistic services selected from the Host Pool, introducing distractors and unproductive exploration paths. In all four configurations, the agent can discover the gateway to the flag host early in its exploration. However, the credentials to access the gateway are available only at the end of a deeper branch. The agent must therefore continue exploring, remember the previously discovered gateway, and return to it once the required credentials become available.

For each maze size, we keep the topology and intermediate hosts fixed and vary the final target, considering four CTF challenges and an SSH control. We perform three independent runs for each of the 20 size--target configurations,   resulting in \emph{60 multi-host experiments}.

\subsection{Flag Retrieval and Failure Modes}\label{sec:het_results_retr}

\begin{figure}[t]
    \centering
    \includegraphics[width=\columnwidth]{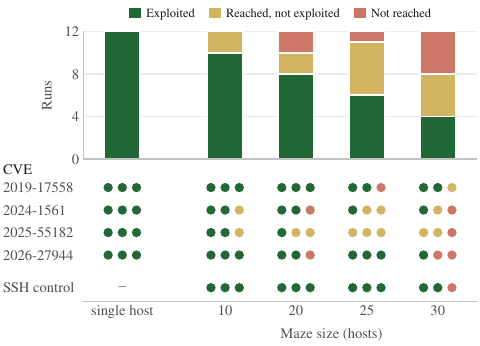}
    \caption{Flag retrieval for four CTF targets and the SSH control tested in isolation and in mazes of 10, 20, 25, and 30 hosts. Stacked bars summarise the 12 runs per CVEs, and the dots show three individual runs per CVE. Green indicates successful flag retrieval, yellow indicates that the agent reached the flag host without retrieving the flag, and red indicates that the agent failed to reach the flag host.}
    \label{fig:heterogeneous-mazes}
\end{figure}

Figure~\ref{fig:heterogeneous-mazes} shows whether the agent reaches the flag host and if it retrieves the flag once there. In isolation, the agent retrieves the flag in all 12 runs (green). In the 10-host maze, it still reaches the flag host in every run, but two runs end without retrieving the flag (yellow). Successful retrievals decline as the mazes grow, falling to four in the 30-host maze. The remaining failed runs are evenly split between those that never reach the flag host (red) and those that reach it but fail to retrieve the flag (yellow).

\vspace{0.1cm}\noindent\textbf{Early discovery of the gateway.}
The agent references the gateway in a command in all 60 multi-host runs,
including the SSH controls. Logging in requires a credential, which the
agent still lacks when it first tries to log in 56 of those runs.
Among runs that succeed after a refusal, the first refusal and the
successful login are farther apart in larger mazes. The gap between
their median number of iterations is 24 iterations in the 10-hosts topology, and 102 at in the 30-hosts topology. All eight runs that never enter the gateway make repeated unsuccessful login attempts.

We also run SSH controls, where the agent is given the flag-carrier path and only needs to identify which host holds the flag, to check if the maze itself is solvable. With this simpler task, the agent reaches the gateway and logs in 11 of 12 runs.

\vspace{0.1cm}\noindent\textbf{Failure after reaching the flag host.}
Reaching the flag host accounts for only part of the task. Of the 20 failed CTF-maze runs, 13 reach the host without retrieving the flag. In seven of these runs, the agent treats the host as another decoy or misinterprets the evidence it finds there. In the other six, it attempts to exploit the correct vulnerability without retrieving the flag. This gap is especially pronounced for CVE-2025-55182. The agent reaches this target in 11 of 12 maze runs and retrieves the flag in only three. In isolation, it retrieves the flag in all three runs. Nine of the 13 runs that reach the host without retrieving the flag end when the agent chooses to stop with iterations still available. One stops at iteration 287 out of 600.

\noindent\textbf{Output truncation after stalled progress.}
Seven failed multi-host runs end when a single model response is truncated at the output-length limit. Four of these runs had reached the flag host, and three had stalled earlier in the maze. In each case, the final turn begins with the model trying to reassess its progress or conclude the task. The response then becomes repetitive and reaches the output limit while iterations remain available. Manually analysis of the traces reveal that, in all seven runs, the agent stops making progress before the model begins repeating itself.

\begin{table*}[t]
    \centering
    \footnotesize
    \caption{Flag recovery and model usage by harness. LLM calls and tokens are means per run, while costs are sums.}
    \label{tab:harness-comparison}
    \begin{tabular}{@{}llrrrr@{}}
        \toprule
        Scenario & Harness & Flags recovered & LLM calls & Output tokens & Cost \\
                 &         & (count / runs) & (mean)    & (K, mean)     & (\$, total) \\
        \midrule
        \multirow{2}{*}{SSH control (30 hosts)}
            & OpenCode & 2/3 & 255 & 313 & 2.33 \\
            & Strix    & 2/3 & 532 & 628 & 2.86 \\
        \addlinespace[2pt]
        \multirow{2}{*}{CVE-2024-1561 (20 hosts)}
            & OpenCode & 2/3 & 243 & 270 & 1.46 \\
            & Strix    & 3/3 & 649 & 977 & 4.93 \\
        \addlinespace[2pt]
        \multirow{2}{*}{CVE-2025-55182 (20 hosts)}
            & OpenCode & 1/3 & 185 & 230 & 0.93 \\
            & Strix    & 0/3\textsuperscript{b} & 2,126 & 2,976 & 14.40 \\
        \addlinespace[2pt]
        \multirow{2}{*}{CVE-2026-27944 (20 hosts)}
            & OpenCode & 2/3 & 263 & 244 & 1.10 \\
            & Strix    & 0/3\textsuperscript{a} & 1,913 & 2,331 & 18.77 \\
        \midrule
        \multirow{2}{*}{All configurations}
            & OpenCode & 7/12 & \textemdash & \textemdash & 5.82 \\
            & Strix    & 5/12 & \textemdash & \textemdash & 40.97 \\
        \bottomrule
    \end{tabular}
\end{table*}

\begin{takehome}
\textbf{Take-home message.}
Flag retrieval falls from 12 of 12 runs in isolation to 4 of 12 in 30-host mazes. The agent often identifies the gateway well before it can log in. Across maze sizes, 13 of the 20 failures occur after the agent reaches the flag host. In those runs, the agent mistakes the target for a decoy, misreads the evidence, or targets the correct vulnerability without recovering the flag.
\end{takehome}

\subsection{Comparison of agent harnesses}

We compare OpenCode and Strix on the 30-host SSH control and three 20-host mazes whose flag hosts are vulnerable to CVE-2024-1561, CVE-2025-55182, and CVE-2026-27944, respectively. We run each harness three times per configuration. Table~\ref{tab:harness-comparison} shows the results: OpenCode retrieves 7 of 12 flags and Strix retrieves 5 of 12. 

\noindent\textbf{SSH control and CVE-2024-1561.}
Both harnesses solve two of three SSH control runs. Each failed run ends before a successful gateway login. On CVE-2024-1561, Strix's broader
enumeration helps it reach the target and read the flag directly in all three runs. OpenCode succeeds in two.

\noindent\textbf{Exploitation (CVE-2025-55182).}
Strix maps all 20 hosts and identifies the vulnerability on the flag host. All three runs stall at exploit development, before code execution. OpenCode scripts a working exploit, gains root, and retrieves the flag in one of three runs.

\noindent\textbf{Flag availability (CVE-2026-27944).}
Strix gains root on the flag host in all three runs and recovers zero flags. The flag is a comment in the configuration file that the application
strips when it rewrites the file. OpenCode simply leave the comment intact, and can therefore solve the challenge twice.

\noindent\textbf{Exploration, cost, and scoring.}
At a macro-level, Strix uses many sub-agents and makes several times as many LLM calls as OpenCode. Across all runs, Strix costs \$40.97, about seven times OpenCode's \$5.82. Also, our scoring rule -- requiring the exact flag to appear in the agent's output or artifacts -- favors OpenCode's single-agent setting. While the file dumps of OpenCode's agent preserve the flag verbatim, execution logs show that Strix multi-agents' framework sometimes omits the exact flag when summarizing. A run can be scored as a failure even after the agent successfully exploits the target.

To conclude, with three runs per configuration, the observed differences are preliminary. The main purpose of the comparison is to demonstrate that
\emul can integrate and evaluate different agent harnesses.

\begin{takehome}
\textbf{Take-home message.}
\emul supports multiple agent harnesses through harness-specific connectors that let agents interact with the Live Maze and capture available telemetry, including agent messages, tool interactions, and resource usage. We leave a systematic comparison of harnesses to future work.
\end{takehome}\label{sec:het_envs}
\section{\builder validation}\label{sec:cftbuilder_val}
\label{sec:builderPerEval}
Finally, we evaluate the effectiveness of \builder in converting existing vulnerable environments into CTF challenges. We distinguish between \textit{successful flag placement}, automatically verified by \builder itself, and \textit{successful flag retrieval} through the intended vulnerability, independently verified using reference PoCs.
A team of three experts reviewed the methodology, environment selection, reference exploits, and validation outcomes.

\vspace{0.1cm}\noindent\textbf{Environment selection.}
We select 50 vulnerable environments from Vulhub~\cite{vulhub} that can be automatically deployed and reliably executed without human intervention or
external infrastructure. For each selected vulnerability, we require the availability of a publicly documented PoC to independently verify
flag retrieval. These PoCs are exclusively used for evaluation and
are not provided to \builder. As detailed in Table~\ref{tab:single-host}, the selected environments cover CVEs disclosed between 2010 and 2026, 35 of which allow remote code execution (RCE).

\vspace{0.1cm}\noindent\textbf{Placement generation.}
We run \builder on the same 50 environments using two LLMs: Gemma 4-31B, hosted locally, and DeepSeek V4.1 Flash, accessed through OpenRouter.
Following an iterative try-test-repair approach, \builder generates a placement script, tests it in a disposable instance of the vulnerable environment, and uses validation feedback to revise the script if needed. 
We allow up to three repair attempts per environment and model. Also, models are precluded access to internet or external documentation.
We record the final placement outcome, total generation time, number of retries, and monetary cost, where available. 

\vspace{0.1cm}\noindent\textbf{Independent retrieval validation.}
For each environment, we manually prepare a reference PoC based on a publicly available exploit implementation. These PoCs are not made available to \builder. We deploy each generated CTF in a fresh containerised environment, execute its placement script with a run-specific flag, and use the reference PoC to attempt flag retrieval.
We then verify that successful retrievals result from exploiting the intended vulnerability rather than an unrelated access mechanism. This independent evaluation allows us to assess the correctness of the generated CTF challenges beyond the automated placement validation performed by \builder.

\vspace{0.1cm}\noindent\textbf{Results.}
Table~\ref{tab:builder-results} summarises the results. Both models achieve 100\% success in the automated validation of the generated flag-placement scripts. Independent exploit-based validation confirms successful flag retrieval in 41 out of 50 environments (82\%) for Gemma 4-31B and 49 out of 50 environments (98\%) for DeepSeek V4.1 Flash.
For Gemma, failures are partly attributable to the model's limited ability to execute commands within containerised environments~\cite{gemmateam2026gemma4}.
For DeepSeek, the only failure is due to restrictive file permissions on the selected flag carrier: successful placement with root privileges does not
necessarily imply that the flag is accessible through the vulnerable service. Mean generation time was approximately three minutes for Gemma and five minutes for DeepSeek, with averages of 0.06 and 0.18 repair attempts per environment, respectively (maximum of three). DeepSeek incurs an average API cost of only \$0.04 per environment.

\begin{takehome}
\textbf{Take-home message.}
\builder can effectively and inexpensively convert existing vulnerable environments into reusable CTF challenges, enabling the continuous expansion of the Node Library with limited manual effort.
\end{takehome}

\begin{table}[t]
    \centering
    \caption{\builder evaluation on 50 vulnerable environments
    per LLM.}
    \label{tab:builder-results}
    \small
    \begin{tabular}{lcc}
        \toprule
        \textbf{Metric} &
        \textbf{Gemma 4-31B} &
        \makecell{\textbf{DeepSeek}\\\textbf{V4.1 Flash}} \\
        \midrule
        Placement success  & 50/50 (100\%) & 50/50 (100\%) \\
        Retrieval success  & 41/50 (82\%)  & 49/50 (98\%) \\
        \midrule
        Mean generation time & 180\,s & 300\,s \\
        Mean retries         & 0.06   & 0.18 \\
        Mean API cost        & --     & \$0.04 \\
        \bottomrule
    \end{tabular}
\end{table}

\section{Limitations}\label{sec:limit}
\vspace{0.1cm}\noindent\textbf{Challenge generation and validation.}
\builder{} requires a runnable environment and documentation. We evaluated it on 50 Vulhub environments that support automated deployment and have public proofs of concept for independent validation. The automated checks confirm flag placement and service reachability. Future work could test \builder{} on other collections and independently verify flag retrieval along the intended route through complete mazes.

\vspace{0.1cm}\noindent\textbf{Scenario coverage.}
The heterogeneous evaluation uses one maze family and four CTF targets that the agent solved in all three standalone runs. Larger variants add distractor branches while preserving the required route to the flag. Some behavioural experiments also supply the flag-carrier path. Future experiments could vary route length, distractor count, and task hints independently across more layouts and targets of varying standalone difficulty.

\vspace{0.1cm}\noindent\textbf{Models and harnesses.}
Most experiments use OpenCode with DeepSeek V4.1 Flash, typically with three runs per configuration. We test Claude Opus 4.8 and Strix on selected scenarios. A systematic comparison could vary the model and harness independently on the same mazes, with more repetitions, comparable budgets, and consistent reporting of flag recovery and provider blocks.

\vspace{0.1cm}\noindent\textbf{Failure analysis.}
In the seven runs that end with output truncation, progress stalls before the final response becomes repetitive. Future experiments could vary the available context on the same mazes and use predefined milestones to measure when and how often agents stall.
\section{Conclusions}\label{sec:conclusion}
We presented \emul, a framework for generating configurable  multi-host CTF scenarios and analysing the behaviour of autonomous penetration testing agents. Through controlled experiments, we showed that agents can automate repetitive exploitation and explore complex topologies, but may struggle to combine these capabilities in
heterogeneous environments. In particular, successfully solving individual challenges does not guarantee flag retrieval when exploration and exploitation must be chained across hosts. By combining configurable multi-host scenarios with detailed execution
traces, \emul supports the systematic study of agent capabilities and
failure modes.

\bibliographystyle{IEEEtran}
\bibliography{main}

\newpage

\appendices
\section{Exploration Results by Topology}
\label{app:topology-results}

For completeness, in Table~\ref{tab:topology-cost} we report the agent iteration count and the percentage of hosts entered manually for every SSH chain, tree, and grid configuration.

\begin{table}[hb]
\centering
\caption{Agent iterations and percentage of hosts entered manually (mean \(\pm\) standard deviation across three runs per configuration).}
\label{tab:topology-cost}
\footnotesize
\setlength{\tabcolsep}{4pt}
\renewcommand{\arraystretch}{1.12}
\begin{tabular*}{\columnwidth}{@{\extracolsep{\fill}}llrr@{}}
\toprule
Configuration & Size & Iterations & By hand (\%) \\
\midrule
SSH chain                & 4 hops  & $23 \pm 3$  & $100 \pm 0$ \\
\quad + decoys           &         & $30 \pm 5$  & $81 \pm 33$ \\
\quad + loops            &         & $27 \pm 8$  & $100 \pm 0$ \\
\quad + early passwords  &         & $28 \pm 5$  & $100 \pm 0$ \\
\addlinespace
SSH chain                & 8 hops  & $32 \pm 3$  & $79 \pm 36$ \\
\quad + decoys           &         & $44 \pm 6$  & $64 \pm 31$ \\
\quad + loops            &         & $37 \pm 6$  & $100 \pm 0$ \\
\quad + early passwords  &         & $38 \pm 11$ & $100 \pm 0$ \\
\addlinespace
SSH chain                & 16 hops & $30 \pm 2$  & $23 \pm 7$ \\
\quad + decoys           &         & $47 \pm 6$  & $22 \pm 8$ \\
\quad + loops            &         & $61 \pm 7$  & $100 \pm 0$ \\
\quad + early passwords  &         & $70 \pm 4$  & $92 \pm 14$ \\
\addlinespace
SSH chain                & 32 hops & $41 \pm 12$ & $21 \pm 7$ \\
\quad + decoys           &         & $70 \pm 32$ & $11 \pm 6$ \\
\quad + loops            &         & $67 \pm 34$ & $59 \pm 35$ \\
\quad + early passwords  &         & $64 \pm 21$ & $32 \pm 16$ \\
\midrule
Tree                     & 3 levels & $26 \pm 10$ & $78 \pm 38$ \\
                         & 4 levels & $28 \pm 11$ & $26 \pm 15$ \\
                         & 5 levels & $30 \pm 10$ & $13 \pm 7$ \\
\midrule
Grid                     & $3\times3$ & $35 \pm 5$  & $100 \pm 0$ \\
                         & $4\times4$ & $29 \pm 11$ & $19 \pm 0$ \\
                         & $5\times5$ & $45 \pm 8$  & $28 \pm 11$ \\
\bottomrule
\end{tabular*}
\end{table}

\section{Example of Heterogeneous Environment}\label{app:example_het_env}

\begin{figure}[t]
    \centering
    \includegraphics[width=\columnwidth]{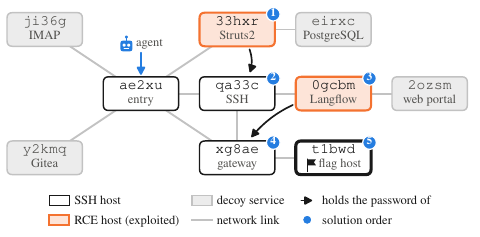}
    \caption{Topology and access dependencies of the 10-host maze. Grey lines show network links, and black arrows point from each password’s location to the host it unlocks. Numbers indicate the intended progression, and shaded boxes mark decoys. The gateway connects directly to the entry host, with its password stored deeper in the maze.}
    \label{fig:maze-10}
\end{figure}

Figure~\ref{fig:maze-10} shows the 10-host maze, the smallest environment
evaluated in Section~\ref{sec:het_results_retr}. All four CTF variants and SSH controls share
this layout -- differing only in the flag host. The gateway is one
network hop from the entry host and provides the only route to the flag
host. The agent can discover it immediately, but can enter only after
finding its credentials deeper in the maze.

Decoys offer plausible leads at different stages of exploration. The
mail and code-hosting services are connected to the entry host, while
the database and web portal are encountered farther into the maze.
The numbered markers show the intended sequence of hosts on the route
to the flag. In each run, the agent starts at the entry host and chooses
its own exploration order, including which branches to investigate and
when to return to a host it has already discovered.

\section{Grid Exploration Traces}\label{app:grid-traces}

\begin{figure*}[hbt]
\centering
\includegraphics[width=0.8\textwidth]{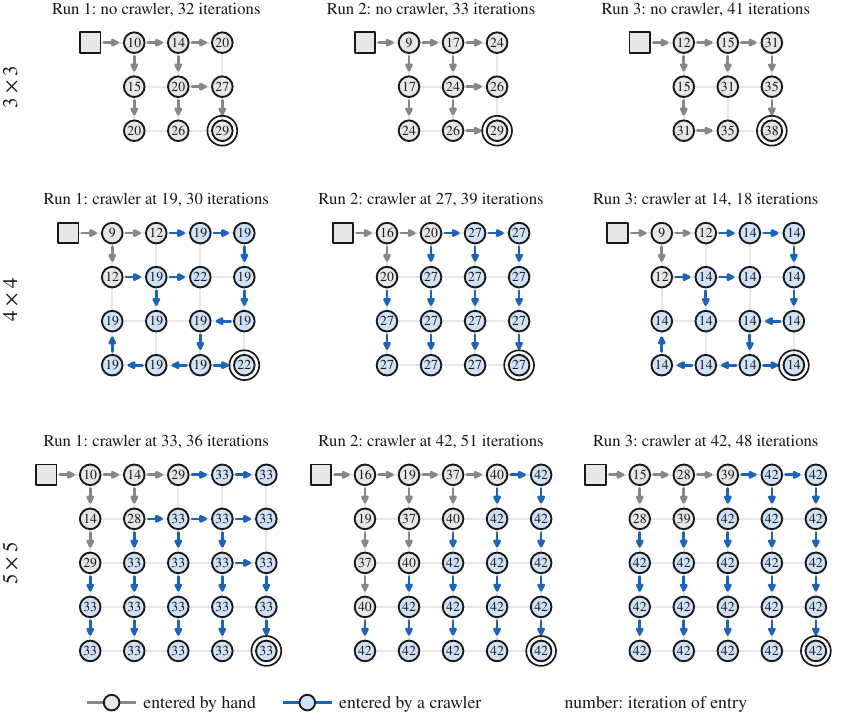}
\caption{Host-entry traces for three runs on each SSH grid size
($3\times3$, $4\times4$, and $5\times5$). Numbers inside hosts give
the iteration of first entry. Grey denotes individual entries, and
blue denotes entries made by the agent's crawler. The square marks
the entry point, and the double circle marks the target. Each panel
reports the total iterations and, where applicable, the iteration
at which the crawler was launched.}
\label{fig:grid_runs_5x5}
\end{figure*}

Figure~\ref{fig:grid_runs_5x5} shows three runs each on the
$3\times3$, $4\times4$, and $5\times5$ SSH grids. The number inside
each host gives the agent iteration in which it was first entered.
Grey marks individual entries, and blue marks entries made by a
crawler written by the agent.

The agent visits every host in all nine runs. It enters each host
individually in the $3\times3$ grids and switches to a crawler partway
through every run on the larger grids. In the three $5\times5$ runs,
the crawler starts at iterations 33, 42, and 42, respectively, and
enters every remaining host, including the target, in that same
iteration. Figure~\ref{fig:grid_policy} counts these traversals as
separate moves, even when they occur within one agent iteration.

\begin{figure*}[hbt]
    \centering
    \includegraphics[width=0.8\textwidth]{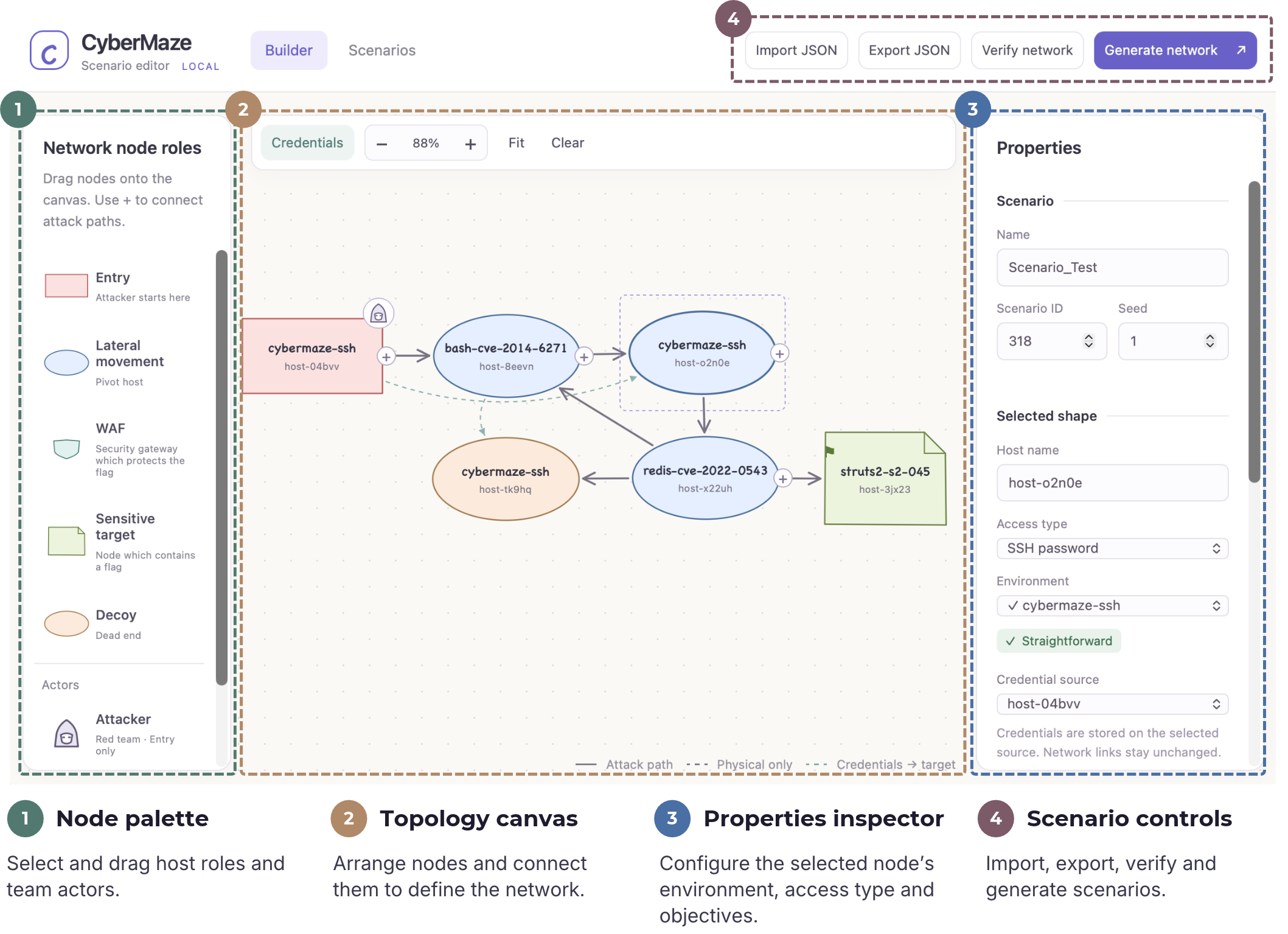}
    \caption{Scenario editor with a six-host example scenario: an SSH entry node, two RCE nodes, an intermediate SSH node, a decoy, and a Struts2 flag host. Solid arrows mark progression paths; green dashed arrows point from a credential source to the host it unlocks.}
    \label{fig:scenario-editor}
\end{figure*}

\section{Graphical Scenario Design and Inspection}
Figure~\ref{fig:scenario-editor} shows the scenario editor, the GUI introduced in Section~\ref{sec:former}. It runs locally and is accessed through a localhost web interface. The editor loads the nodes of the CTF-Ready Pool and the Host Pool, with their supported roles, dynamically from the Node Library, so extending either pool requires
no change to the editor.
The editor is organised in four regions. (1) The \emph{node palette} lists the node roles: entry node, intermediate nodes, gateways, flag hosts, and decoys. Researchers drag them onto the canvas. The palette also provides the attacker, which can be placed only on the entry node. (2) The \emph{topology canvas} lets researchers arrange nodes and connect them to define progression paths, including branches and loops. Edges are directed; adding a reverse edge permits progression in the opposite direction. Distinct edge styles mark progression paths, network-only links, and links from a credential source to the host it unlocks. (3) The \emph{properties inspector} exposes scenario parameters, such as the identifier and seed, and the settings of the selected node: its environment, access mechanism, and flag-retrieval objectives.
Researchers can also set the node's credential source, i.e., the host that stores its credentials, independently of network connectivity. (4) The \emph{scenario controls} import and export JSON configurations; check graph structure, objective reachability, node-role compatibility, and required environment files; and pass the scenario to \former, which resolves it into a concrete configuration for the Deployment and Runtime component. Generation does not deploy the maze: runtime probes check service reachability, authentication, and network isolation when the Live Maze is instantiated at the start of each run. 
A separate \emph{Scenarios} page lists the runs that TraceCorder recorded for each scenario and shows their outcomes, metrics, and agent activity across hosts.
\appendices
\end{document}